\documentclass[11pt,a4paper]{article}
\usepackage[T1]{fontenc}
\usepackage[utf8]{inputenc}
\usepackage{newtxtext,newtxmath}
\usepackage[margin=0.88in]{geometry}
\usepackage{microtype}
\usepackage{graphicx}
\usepackage{booktabs,tabularx,array,longtable}
\usepackage{xcolor}
\usepackage{enumitem}
\usepackage{caption}
\usepackage{placeins}
\usepackage{needspace}
\usepackage{fancyhdr}
\usepackage{tikz}
\usetikzlibrary{arrows.meta,positioning}
\usepackage{amsmath}
\usepackage{xurl}
\usepackage[colorlinks=true,linkcolor=black,citecolor=black,urlcolor=blue]{hyperref}
\definecolor{LinkBlue}{HTML}{24405C}
\definecolor{RoadBlue}{HTML}{244C66}
\definecolor{RoadTeal}{HTML}{167B78}
\definecolor{RoadLight}{HTML}{F1F5F7}
\hypersetup{urlcolor=LinkBlue,pdftitle={Anydev-Auto: A Self-Improving System for AI Inference, from Human-in-the-Loop to Fully Automatic},pdfauthor={Liang Su, David Chen, Jason Li, Kevin Guo, Teresa Lv}}

\setlist[itemize]{leftmargin=1.45em,itemsep=3pt,topsep=3pt}
\setlist[enumerate]{leftmargin=1.6em,itemsep=3pt,topsep=3pt}

\newcolumntype{Y}{>{\raggedright\arraybackslash}X}
\newcolumntype{P}[1]{>{\raggedright\arraybackslash}p{#1}}
\title{\vspace{-1.0cm}\bfseries Anydev-Auto: A Self-Improving System for AI Inference,\\from Human-in-the-Loop to Fully Automatic}
\author{\normalsize Liang Su\textsuperscript{*}, David Chen\textsuperscript{*}, Jason Li\textsuperscript{*}, Kevin Guo, Teresa Lv\\[2pt]\normalsize Anydevice AI}
\date{\small Technical Report \quad November 2026}
\begin{document}
\maketitle
{\renewcommand{\thefootnote}{*}\footnotetext{Equal contribution}}
\vspace{-1.3em}
\begin{abstract}
\noindent Recursive self-improvement (RSI) for AI infrastructure asks whether AI agents can improve the software that AI models run on. Physical AI inference is a demanding case: deploying a model on new hardware means co-optimizing numerical precision, custom kernels, memory layout and graph scheduling across the whole model pipeline. In current customer workflows, each model update takes three to six months of manual systems engineering. Coding agents can write kernel code, but often stall on end-to-end pipelines: they abandon promising optimizations after minor setup errors, repeat failed experiments across long sessions or stop too early. To address these bottlenecks, we propose Anydev-Auto -- a self-improving system for AI inference infrastructure built from a worker agent, a Verified Harness and recursive self-improvement (RSI). It searches for, validates, improves and reuses deployment strategies, and produces the fastest engine for Physical AI on top of our open-source engine: \href{https://github.com/flashrt-project/FlashRT}{FlashRT}. Within each optimization run, a coding worker agent searches and measures runtime changes on FlashRT. The Verified Harness, centered on a stateful Verifier, checks the evidence after each measurement, restores context after compaction and controls task exit. Across runs, RSI turns guidance gaps found in completed runs into updated harness rules for later runs. On LingBot-VA and NVIDIA Jetson AGX Thor, the worker agent alone reaches $3.37\times$ over BF16, adding the Verified Harness reaches $4.86\times$, and the full system with RSI reaches $10.1\times$ ($920.9\text{ ms}$) with $100\%$ native CUDA Graph execution. In controlled harness-evolution tests from a fixed runtime snapshot, guidance from the RSI-evolved Verifier yields an engine $1.97\times$ faster than an early Verifier does and $2.27\times$ faster than the same frontier agent without guidance ($1313.80\text{ ms}$ vs.\ $2976.67\text{ ms}$). In other deployments, Anydev-Auto runs $5.29\times$ faster than BF16 ($2.53\times$ faster than official FP8) on FLUX 3 Action (RTX 5090), $6.49\times$ faster than PyTorch, $2.45\times$ faster than TensorRT on $\pi_{0.5}$ (Thor) and $26.07\times$ faster than OpenPI on $\pi_{0.5}$ (RTX 5090). Reusing RSI experience on Deformable DETR cuts input tokens by $94.5\%$, and one optimization run costs roughly \$110--\$125 in API fees. The cognitive RSI agent now carries out the diagnosis, revision and testing steps of the self-improvement loop. It diagnoses guidance gaps from run trajectories, writes general Verifier rules and checks each revision in offline paired replay. Its adopted revision corrects two previously missed checks and keeps all six earlier decisions unchanged. A lightweight human approval is the main step left before fully automatic deployment. Anydev-Auto brings RSI to AI inference infrastructure and makes day-0 deployment and fast execution of any frontier model on any device a reality.
\end{abstract}

\section{Introduction}
\label{sec:intro}
Recursive self-improvement (RSI) for AI infrastructure asks whether AI can improve the software stack that AI models run on: the kernels, numerical formats, memory layouts and execution graphs that turn a trained model into a fast and correct engine~\cite{infrarsi,openrsi,rsibench}. Gains in this layer carry forward: every model served on faster infrastructure costs less to run, and faster training and inference shorten the cycle of AI development itself~\cite{rsibench}. Anydev-Auto applies RSI to inference infrastructure, starting with Physical AI, where pipelines are long, latency budgets are strict and every new model or device needs its own engine.

Physical AI policies translate observations and instructions into continuous control actions inside tight real-time loops. Vision-language-action (VLA), vision-action and world-action models must produce actions within strict latency budgets without degrading action quality. On edge and workstation GPUs, real-time execution requires co-designing precision tiers, custom kernels, memory layouts, launch scheduling and persistent state across the complete model pipeline. In current customer workflows, this work is repeated for every model update and takes an estimated three to six months; we propose Anydev-Auto, a self-improving agent system, to cut that cycle into days.

Anydev-Auto is a self-improving system for inference infrastructure consisting of a worker agent, a Verified Harness and recursive self-improvement (RSI). It searches for, validates, improves and reuses deployment strategies, and executes with our fastest engine FlashRT~\cite{flashrt}, which co-designs the inference pipeline with the model and hardware. It combines deep operator fusion, launch overlap and state reuse across control steps, and achieves $1.3$--$3.7\times$ speedups over compiled baselines at matched 16-bit precision. In Anydev-Auto, the worker agent (coding agent) works directly on the open-source FlashRT codebase,\footnote{\url{https://github.com/flashrt-project/FlashRT}} and uses its execution engine, native kernels and model integrations as the foundation of the engine it builds. Each new model--hardware pair still needs systematic experiments to find which kernel implementations, precision tiers and graph-capture topologies work together end to end.

A coding worker agent can replace an attention kernel, fuse operators and capture a pipeline in CUDA Graphs. We call one worker-agent session an \emph{optimization run}; it spans many experiments that implement and evaluate candidate changes. Over a long run, an unguided worker agent typically fails in two broad ways, \emph{premature abandonment} and \emph{redundant or unverified search}, which Section~\ref{sec:failures} breaks down further. The worker may abandon a high-value optimization such as FlashAttention-4 after a superficial library-loading or tensor-stride error, before its full-model speed has been tested. A change that looks promising in isolation can also slow down the full pipeline. In our LingBot-VA/Thor optimization series, fusing separate quantization kernels removed $4,320$ kernel launches per cycle but made the complete model $257\text{ ms}$ slower. This counter-intuitive negative result has to be kept, or the worker may spend hours re-testing it after context compaction.

\begin{figure}[!ht]
\centering
\resizebox{\linewidth}{!}{
\begingroup
\newcommand{\overviewtitle}[1]{{\fontsize{10.5}{12.5}\selectfont\bfseries #1}\par\vspace{4pt}}
\newcommand{\overviewstage}[3][2.75cm]{\begin{minipage}[t][1.65cm][t]{#1}\raggedright\overviewtitle{#2}#3\end{minipage}}
\newenvironment{overviewitems}{\begin{itemize}[leftmargin=1.0em,label=\textbullet,itemsep=2pt,topsep=0pt,parsep=0pt,partopsep=0pt]}{\end{itemize}}
\begin{tikzpicture}[
 box/.style={draw=RoadBlue!55,rounded corners=4pt,fill=white,align=left,font=\sffamily\fontsize{9}{11}\selectfont,inner sep=8pt},
 stage/.style={box,draw=RoadTeal!65,text width=2.75cm,minimum height=2.05cm,inner sep=6.5pt},
 arrow/.style={-{Latex[length=2mm]},thick,draw=RoadBlue!85},
 rsiarrow/.style={-{Latex[length=2mm]},thick,draw=RoadTeal!90!black},
 labeltext/.style={font=\sffamily\fontsize{8.2}{10}\selectfont,text=RoadBlue},
 chip/.style={draw=RoadBlue!60,rounded corners=3pt,fill=white,font=\sffamily\fontsize{8.6}{10}\selectfont,text=RoadBlue!95!black,minimum height=0.62cm,inner sep=4pt,text width=2.85cm,align=center}]

\filldraw[fill=RoadBlue!4,draw=RoadBlue!25,rounded corners=6pt] (-2.30,-1.55) rectangle (14.30,2.05);
\node[font=\sffamily\bfseries\fontsize{11}{13}\selectfont,text=RoadBlue] at (6.0,1.62) {Execution loop: search and validate};
\node[labeltext] at (6.0,1.18) {Within one optimization run};

\node[box,text width=4.55cm,minimum height=1.90cm] (worker) at (0.90,-.22) {
 \overviewtitle{Worker agent + FlashRT}
 \begin{overviewitems}
 \item Auto-search implementations
 \item Test quality and latency
 \end{overviewitems}};

\node[box,text width=4.95cm,minimum height=1.90cm] (verifier) at (11.00,-.22) {
 \overviewtitle{Verified Harness (Verifier)}
 \begin{overviewitems}
 \item Retain experimental state
 \item Guide tests, compaction \& exit
 \end{overviewitems}};

\draw[arrow] ([yshift=0.28cm]worker.east) -- node[above,labeltext]{Measurements} ([yshift=0.28cm]verifier.west);
\draw[arrow] ([yshift=-0.28cm]verifier.west) -- node[below,labeltext]{Guidance} ([yshift=-0.28cm]worker.east);

\filldraw[fill=RoadTeal!4,draw=RoadTeal!30,rounded corners=6pt] (-2.30,-7.25) rectangle (14.30,-2.80);
\node[font=\sffamily\bfseries\fontsize{11}{13}\selectfont,text=RoadTeal] at (6.0,-3.20) {RSI loop: improve and reuse};
\node[labeltext,text=RoadTeal] at (6.0,-3.63) {Between optimization runs};

\filldraw[fill=RoadTeal!9,draw=RoadTeal!60,rounded corners=5pt,line width=0.75pt] (-1.90,-6.90) rectangle (9.85,-4.05);
\node[font=\sffamily\bfseries\fontsize{9.5}{11}\selectfont,text=RoadTeal!85!black,anchor=west] at (-1.65,-4.37) {Cognitive RSI agent};

\node[stage,fill=white] (diag) at (0.00,-5.67) {
 \overviewstage{1. Diagnose}{
 \begin{overviewitems}
 \item Reconstruct run
 \item Find missed checks
 \end{overviewitems}}};

\node[stage,fill=white] (revise) at (3.98,-5.67) {
 \overviewstage{2. Revise}{
 \begin{overviewitems}
 \item Write Verifier rule
 \item Update search tools
 \end{overviewitems}}};

\node[stage,fill=white] (tests) at (7.95,-5.67) {
 \overviewstage{3. Replay test}{
 \begin{overviewitems}
 \item Verify correction
 \item Keep valid decisions
 \end{overviewitems}}};

\node[stage,text width=3.40cm,draw=RoadTeal,line width=.9pt,fill=RoadTeal!6] (human) at (12.10,-5.67) {
 \overviewstage[3.40cm]{4. Human approval}{
 \begin{overviewitems}
 \item Review change
 \item Approve change
 \end{overviewitems}}};

\draw[rsiarrow] (diag) -- (revise);
\draw[rsiarrow] (revise) -- (tests);
\draw[rsiarrow] (tests) -- (human);

\draw[arrow] (verifier.south) -- (11.00,-2.18) -- node[above,labeltext]{Run records} (0.00,-2.18) -- (0.00,-4.05);
\draw[rsiarrow] (human.east) -- (14.85,-5.67) -- (14.85,-.22) -- (verifier.east);
\node[rotate=90,labeltext,text=RoadTeal,fill=white,inner sep=3pt] at (14.85,-2.50) {Adopt for next run};

\draw[RoadBlue!70,dashed,line width=0.9pt,rounded corners=5pt,fill=RoadBlue!3] (-2.30,-9.00) rectangle (14.30,-7.65);
\draw[RoadBlue!85,line width=1.1pt] (-1.80,-8.20) arc[start angle=180,end angle=0,x radius=0.16,y radius=0.20];
\filldraw[fill=RoadBlue!85,draw=RoadBlue!85,rounded corners=1pt] (-1.90,-8.62) rectangle (-1.38,-8.20);
\node[anchor=west,align=left,text width=3.55cm,font=\sffamily\fontsize{9}{11}\selectfont,text=RoadBlue!95!black] at (-1.15,-8.32)
 {\textbf{Protected}\\[-1pt]{\fontsize{8.2}{10}\selectfont outside both loops;\\[-1pt]revisions cannot edit}};
\node[chip] at (4.80,-8.32) {Delivery requirements};
\node[chip] at (8.36,-8.32) {Independent\\acceptance checker};
\node[chip] at (11.92,-8.32) {Cognitive RSI\\agent code};
\end{tikzpicture}
\endgroup}
\caption{\textbf{Anydev-Auto system overview (Agent + Verified Harness + RSI).} Within each run (\emph{top}), the worker agent and the Verified Harness search for and validate FlashRT optimizations. Between runs (\emph{bottom}), the cognitive RSI agent diagnoses failures, writes revisions and runs replay tests before human approval and adoption for the next run. The execution loop improves the inference infrastructure; the RSI loop improves the harness that guides it. The protected parts sit outside both loops and cannot be revised.}
\label{fig:overview}
\end{figure}
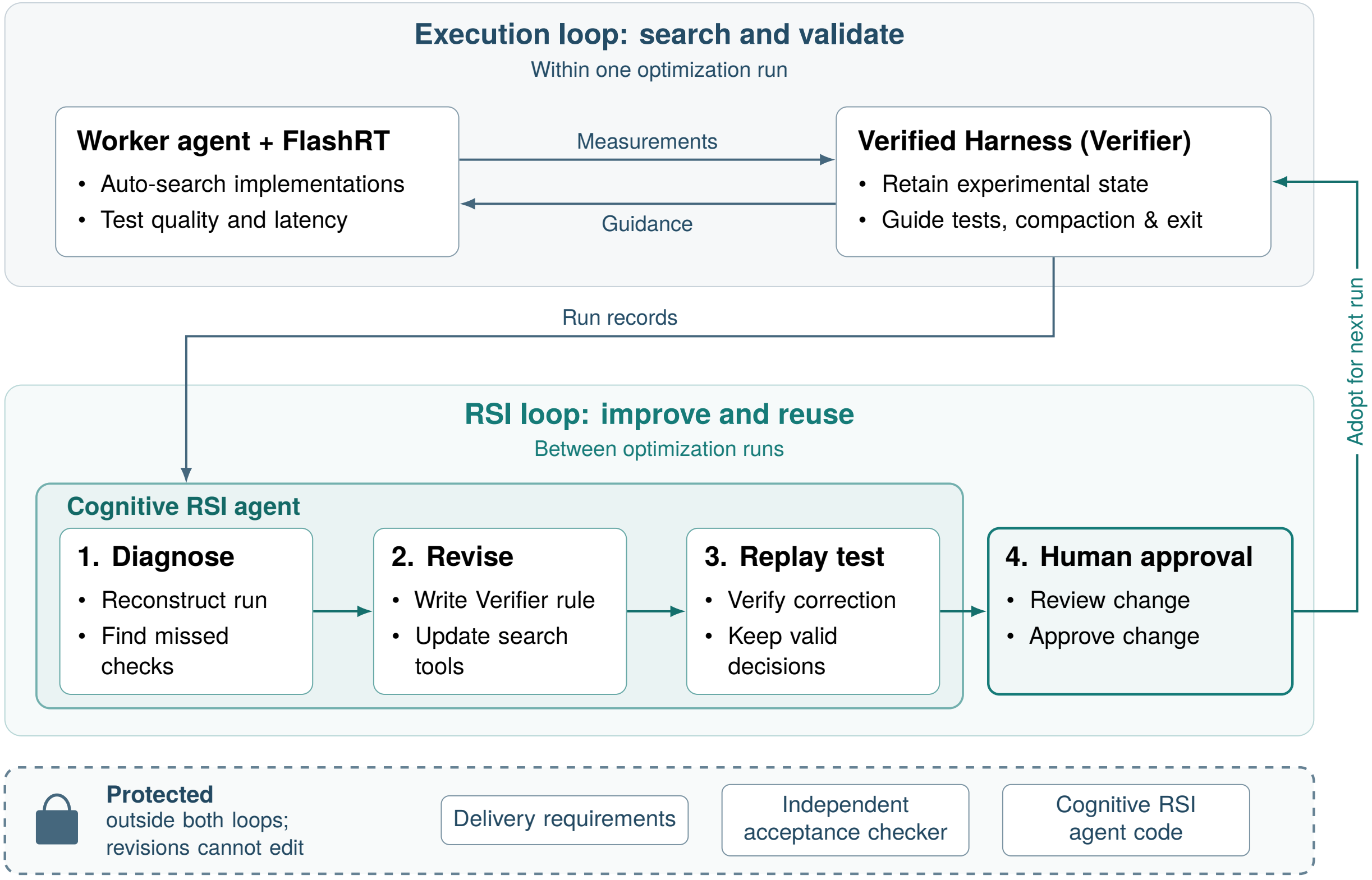

\paragraph{Anydev-Auto: Agent + Verified Harness + RSI.}
Anydev-Auto addresses these failures by combining a worker agent, a Verified Harness and recursive self-improvement (RSI) in two coupled loops that search for, validate, improve and reuse deployment strategies (Figure~\ref{fig:overview}). Two agents work in the system: the \emph{worker agent} optimizes the deployment inside each run, and the \emph{cognitive RSI agent} improves the Verified Harness between runs.

\begin{itemize}
\item \textbf{Execution loop (search and validate).} Within one optimization run, the worker agent searches candidate runtime implementations and tests their quality and latency on FlashRT. The \emph{Verified Harness} keeps the \emph{experimental state} and guides tests, recovery after context compaction and exit checks. It is centered on the stateful \emph{Verifier}, together with protected delivery requirements and an independent acceptance checker (bottom of Figure~\ref{fig:overview}).
\item \textbf{RSI loop (improve and reuse).} Between optimization runs, Anydev-Auto applies recursive self-improvement (RSI) to the Verified Harness without changing the worker model's weights. The \emph{cognitive RSI agent} handles the first three steps: (1) \emph{diagnose}, reconstructing the run and finding missed checks; (2) \emph{revise}, writing a general Verifier rule and updating search tools; and (3) \emph{replay test}, confirming in offline paired replay that the revision fixes the missed checks and keeps valid decisions. In step (4), \emph{human approval}, an expert inspects the change and its evidence and approves it, and the updated Verifier is adopted for the next run. Delivery requirements, the independent acceptance checker and the cognitive RSI agent's own code are protected and sit outside the RSI loop (Section~\ref{sec:evolution-design}).
\end{itemize}

\FloatBarrier

\paragraph{Two levels of recursion.}
Anydev-Auto is recursive at two levels. At the inner level, the worker agent improves the inference infrastructure itself, and each verified change becomes the baseline for the next one, as in the nine cumulative stages that take LingBot-VA from $1374.3$ to $920.9\text{ ms}$ (Table~\ref{tab:ladder}). At the outer level, RSI improves the Verified Harness that guides this work, and each adopted revision guides every later run. One part stays fixed across both levels: the delivery requirements and the independent acceptance checker decide what counts as an improvement, and no revision can change them.

\paragraph{From experimental history to reusable knowledge.}
Today, each new model--hardware deployment needs custom systems engineering, and what engineers learn stays with them. In Anydev-Auto, lessons from each run are written into the Verified Harness as unit-tested rules that govern later runs. Because the Verified Harness is separate from the underlying LLM weights, this knowledge is not tied to one model, hardware target or coding agent.

\begin{figure}[!ht]
\centering
\resizebox{\linewidth}{!}{
\begingroup
\newcommand{\stagecard}[4]{%
 \begin{minipage}[t][3.0cm][t]{4.75cm}\raggedright\sffamily
 \hyphenpenalty=10000\exhyphenpenalty=10000
 {\fontsize{10}{12}\selectfont\bfseries\color{#1}#2\par}
 {\fontsize{10}{12}\selectfont\bfseries #3\par}
 \vspace{5pt}
 \fontsize{8.6}{11}\selectfont #4
 \end{minipage}}
\newcommand{\stagerow}[2]{\textbf{#1:} #2\par\vspace{3pt}}
\begin{tikzpicture}[
 font=\sffamily,
 stagebox/.style={draw=RoadBlue!45,rounded corners=5pt,fill=white,line width=0.7pt,inner sep=7pt,anchor=north},
 stagestep/.style={-{Latex[length=2.4mm,width=2mm]},line width=1.1pt,draw=RoadBlue!70}]

\node[stagebox] (s1) at (0,0) {\stagecard{RoadBlue}{Stage 1}{Human-in-the-loop}{%
 \stagerow{Runs the loop}{engineers}
 \stagerow{Adopts a revision}{engineers}
 \stagerow{Output}{Verifier versions behind the reported gains}}};

\node[stagebox,draw=RoadTeal,line width=1.3pt,fill=RoadTeal!7] (s2) at (5.75,0) {\stagecard{RoadTeal!90!black}{Stage 2}{Agent runs, human approves}{%
 \stagerow{Runs the loop}{cognitive RSI agent}
 \stagerow{Adopts a revision}{human approval per revision}
 \stagerow{Evidence}{paired replay and manifest checks}}};

\node[stagebox,dashed] (s3) at (11.5,0) {\stagecard{RoadBlue}{Stage 3}{Fully automatic}{%
 \stagerow{Runs the loop}{cognitive RSI agent}
 \stagerow{Adopts a revision}{automatic, once replay and manifest checks pass}
 \stagerow{Safeguards}{sampled audits, post-adoption checks and rollback}}};

\draw[stagestep] (s1.east) -- (s2.west);
\draw[stagestep] (s2.east) -- (s3.west);

\node[fill=RoadTeal,text=white,font=\sffamily\bfseries\fontsize{8.2}{10}\selectfont,
  rounded corners=3pt,inner sep=3.5pt] at (s2.north) {We are here};

\shade[left color=RoadBlue!15,right color=RoadTeal!75,rounded corners=3pt]
  (-2.65,-3.80) rectangle (14.15,-4.17);
\node[anchor=west,font=\sffamily\fontsize{8.4}{10}\selectfont,text=RoadBlue!90!black] at (-2.65,-4.50) {More human effort per revision};
\node[anchor=east,font=\sffamily\bfseries\fontsize{8.4}{10}\selectfont,text=RoadTeal!90!black] at (14.15,-4.50) {Full autonomy};
\end{tikzpicture}
\endgroup}
\caption{\textbf{Three stages of the RSI loop.} Engineers ran the loop in Stage 1. The cognitive RSI agent now runs it, and a human approves each revision (Stage 2). In Stage 3, revisions that pass replay and manifest checks are adopted automatically, with sampled audits and rollback as safeguards.}
\label{fig:stages}
\end{figure}
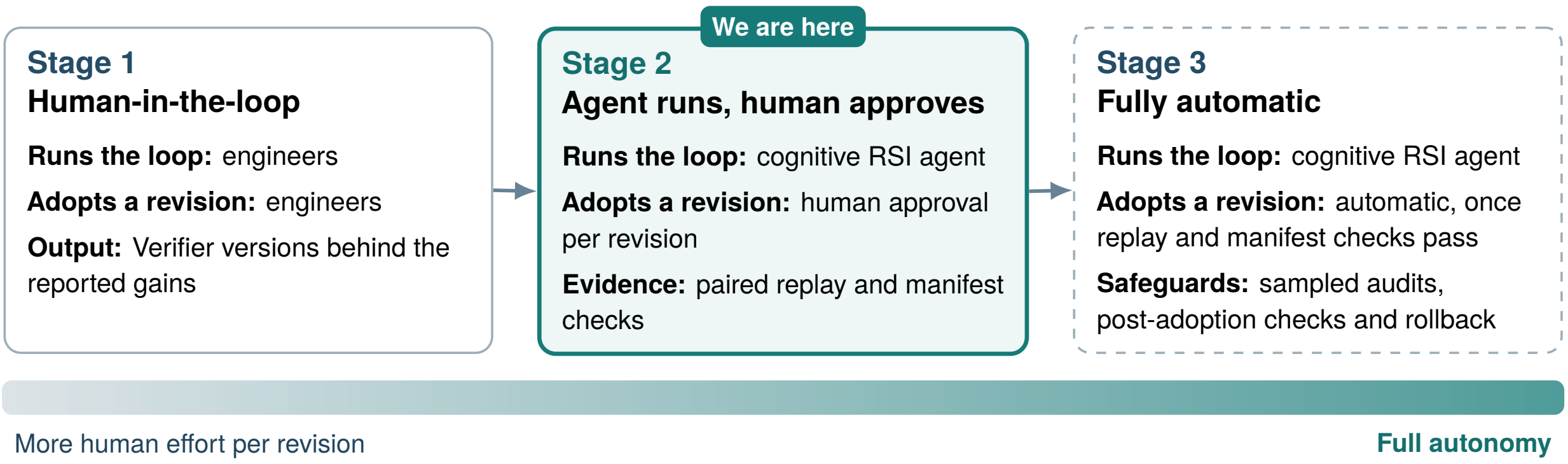

\paragraph{Three stages: from human-in-the-loop to fully automatic.}
Within a single optimization run, the worker agent and the Verified Harness operate autonomously: the worker agent writes and profiles FlashRT code, and the Verifier decides when the evidence supports delivery. Between runs, the RSI loop moves toward full autonomy in three stages (Figure~\ref{fig:stages}):
\begin{enumerate}
\item \textbf{Stage 1: human-in-the-loop RSI.} Engineers reviewed completed run records and revised the Verifier by hand over 19 successive versions. Versions from this series guide the runs behind the $1.97\times$--$2.27\times$ harness-evolution gains (Section~\ref{sec:run-setup}) and the $10.1\times$ end-to-end speedup (Section~\ref{sec:later-worker}).
\item \textbf{Stage 2: cognitive RSI agent with human approval (current).} The cognitive RSI agent reconstructs run trajectories, diagnoses guidance gaps, writes the Verifier revision and tests it in offline paired replay; a human reviews and approves the tested change before it is promoted (Section~\ref{sec:rsi-results}).
\item \textbf{Stage 3: fully automatic RSI.} Revisions that pass paired replay and structural safety checks are promoted automatically, without per-revision human sign-off. Sampled audits, post-adoption checks and automatic rollback serve as safeguards (Section~\ref{sec:outlook}).
\end{enumerate}

\needspace{8\baselineskip}
\paragraph{Summary of contributions.}
This report makes the following contributions:
\begin{itemize}
\item \textbf{A self-improving system for AI inference infrastructure, Anydev-Auto.} It consists of a worker agent, a Verified Harness and recursive self-improvement (RSI). It searches for, validates, improves and reuses deployment strategies, and executes with the fastest engine, FlashRT.
\item \textbf{A Verified Harness for search and validation.} We place persistent experimental reasoning in the Verifier. Using structured experimental state, measurement feedback, recovery after context compaction and exit verification, the Verified Harness reopens rejections that lack evidence and keeps verified negative results, while implementation choices stay with the worker (Section~\ref{sec:system}).
\item \textbf{Recursive self-improvement (RSI) for improvement and reuse.} We evolve the Verified Harness across runs without changing worker weights. The cognitive RSI agent reconstructs run trajectories, diagnoses guidance gaps and validates Verifier revisions in offline paired replay. The adopted revision corrects two missed checks and keeps six earlier decisions unchanged, and the delivery acceptance gates stay protected (Sections~\ref{sec:evolution-design} and~\ref{sec:rsi-results}).
\item \textbf{Frontier results.} Anydev-Auto delivers a $10.1\times$ speedup over BF16 on LingBot-VA ($920.9\text{ ms}$ on Jetson AGX Thor), against $3.37\times$ for the worker agent alone, a $2.27\times$ gain from controlled harness evolution and a $94.5\%$ input-token reduction from RSI reuse on Deformable DETR. It also delivers state-of-the-art speedups on FLUX 3 Action ($5.29\times$), $\pi_{0.5}$ ($6.49\times$--$26.07\times$), GR00T N1.7 ($5.32\times$) and Flint LLM ($680\text{ tokens/s}$), at roughly \$110--\$125 in API fees per run (Section~\ref{sec:results}).
\end{itemize}

\section{The Verified Harness: Search and Validate}
\label{sec:system}
\subsection{Where unguided agents lose performance}
\label{sec:failures}
A capable coding agent does not by itself produce the fastest deployment. RSIBench-Infra evaluates seven agent--model configurations on production training and inference tasks; the two with the highest rate of validated speedups used less than half of their eight-hour budget on average, and its authors call for methods that sustain profiling and refinement after a first success~\cite{rsibench}. QDA reports that an agent given a vendor toolkit and recipe-search skill falls $0.5$--$1.3$ accuracy points behind the same agent working in QDA's search system~\cite{qda}. We see the same pattern in deployment optimization. Table~\ref{tab:failures} lists the failure modes behind it and the part of Anydev-Auto that addresses each.

\begin{table}[htbp]
\centering\small
\begin{tabularx}{\linewidth}{@{}P{3.1cm} Y Y@{}}
\toprule
Failure mode & How it appears in a run & Response in Anydev-Auto \\
\midrule
Premature abandonment & A loading, shape or stride error is recorded as ``this kernel does not help'' & Integration failure leaves speed unknown; the comparison stays open (Section~\ref{sec:experimental-state}) \\
Forgotten negative results & A measured slowdown disappears after context compaction and is tested again & Result kept with its conditions and restored after compaction (Section~\ref{sec:feedback}) \\
Local win, slower pipeline & Fewer kernel launches, but the complete model takes longer & Only full-pipeline measurements update the record (Section~\ref{sec:feedback}) \\
Stale bottleneck & Work continues on an operator that no longer dominates & Profiles tied to a code version; operators re-ranked after each change (Sections~\ref{sec:experimental-state} and~\ref{sec:revisit}) \\
Partial closure & One success on an operator closes its other candidates & Evidence required for each candidate (Section~\ref{sec:rsi-results}) \\
Self-declared completion & The worker reports that it is done & Exit checks use measured evidence, not the worker's labels (Table~\ref{tab:rules}) \\
\bottomrule
\end{tabularx}
\caption{Failure modes of unguided optimization runs and the mechanism that addresses each.}
\label{tab:failures}
\end{table}

\subsection{Architecture and division of roles}
Anydev-Auto keeps persistent experimental reasoning in the Verifier and leaves code exploration and implementation to the worker agent. The worker proposes and implements kernel fusions, precision tiers and CUDA Graph topologies on top of FlashRT; the Verifier maintains the structured record of evidence needed to evaluate those choices across experiments and conversation summaries. Measurement feedback, recovery after context compaction and exit verification apply that record at the points where the worker must decide what to do next. The Verified Harness does not depend on a particular agent and works with Claude Code, Codex, OpenCode and other frontier coding agents.

Before search begins, each run fixes its target workload, required outputs, numerical quality thresholds, sampling schedule and timing protocol (Appendix~\ref{app:protocol}; formalized in Appendix~\ref{app:method-objective}).

\subsection{Experimental state}
\label{sec:experimental-state}
Experimental state is the Verifier's working record of the optimization task: the active code snapshot, verified latency breakdowns, tested candidate hypotheses and open verification checks (Table~\ref{tab:evidence}). Every measurement is linked to the code version, input shapes, cache saturation state and timing procedure that produced it. Results from different workloads are therefore never mixed silently, and profiles are flagged as stale whenever the code changes.

Throughout this report we follow one representative optimization: replacing a model's baseline attention operator with a quantized FlashAttention-4 (FA4) GPU implementation. If the calling code fails to load because of a dispatch or shape error, the experimental state records an \emph{integration failure} and leaves FA4 speed \emph{unknown}, and the Verifier requests the missing performance comparison. If the implementation runs correctly inside the full model and increases latency, the experimental state keeps that \emph{verified negative result} with its input conditions, so later guidance does not repeat the failed experiment.

\begin{table}[htbp]
\centering\small
\begin{tabularx}{\linewidth}{@{}P{2.7cm}Y Y@{}}
\toprule
Record component & Information retained & Role in validation and feedback \\
\midrule
Implementation \& timing & Code version tested, workload shape, full-model latency, and per-operator cost breakdown & Identify active bottlenecks and flag measurements that need updating after code edits. \\
Candidate change & Optimization tried, test conditions, and whether it ran inside the complete model & Distinguish isolated micro-benchmarks from integrated full-pipeline evaluations. \\
Rejection record & Reason for rejecting a change and the empirical measurement supporting it & Distinguish a superficial loading/setup error from a measured full-model slowdown. \\
Unfinished check & Required architectural comparison and empirical evidence still missing & Block premature completion and specify the exact test needed next. \\
\bottomrule
\end{tabularx}
\caption{Experimental state retains the structured evidence needed to validate experiments and determine what remains unfinished.}
\label{tab:evidence}
\end{table}

\paragraph{Order of evidence.}
When records disagree, the Verifier ranks them in a fixed order: (1) reproducible correctness and end-to-end measurements of equal scope; (2) profiler observations on the target hardware and workload; (3) compiler output and inspected generated code; (4) repeated controlled experiments; (5) implementation hypotheses; and (6) the model's prior knowledge or its written conclusions. A lower level cannot overrule a higher one without a new experiment. A missing record means unknown, and one failed attempt means failed under the recorded conditions.

\subsection{Deciding when to revisit or retain a rejection}
\label{sec:revisit}
The Verifier applies three evidence-based rules to guide the search:

\paragraph{1. Request the missing comparison.}
When the worker abandons a candidate implementation that has not yet run correctly inside the full model, the Verifier keeps the comparison open. For LingBot-VA attention on Jetson AGX Thor, a valid evaluation must run inside the deployed pipeline with its actual KV-cache layout and sequence lengths. The Verifier points out the missing measurement and blocks exit until the comparison is resolved.

\paragraph{2. Preserve a completed negative result.}
If an implementation passes numerical quality checks inside the full model but increases end-to-end latency, the Verifier keeps both the slowdown and its test conditions. Later guidance will not ask the worker to rerun the same experiment just because the idea sounds good in theory.

\paragraph{3. Re-evaluate earlier decisions as the pipeline evolves.}
Speeding up one dominant operator moves the latency bottleneck to other stages of the pipeline. The Verifier tracks each operator's share of cost across checkpoints and brings back unfinished comparisons for newly dominant operators, while respecting verified negative results whose conditions have not changed.

\subsection{Guidance after measurements, compaction and attempted exit}
\label{sec:feedback}
The Verified Harness intervenes at three decision points during an optimization run.

\paragraph{Measurement feedback.}
After the worker logs numerical quality, end-to-end timing and profiler results, the Verifier summarizes what improved and which required checks remain open. An isolated kernel micro-benchmark can motivate a full-model test, but only a verified measurement inside the complete pipeline under production conditions updates the accepted performance record.

\paragraph{Context-compaction recovery.}
Long optimization runs often compress conversation history into summaries, and standard agents then forget subtle negative results or unfinished obligations. Right after compaction, a software callback injects a structured recovery briefing with the task objective, active code version, verified timing breakdown, retained negative results and open checks, with direct links to the supporting records.

\paragraph{Exit verification.}
When the worker tries to finish the run, the Verifier checks the current implementation and measurements against all declared delivery requirements: numerical fidelity, full denoising work, $100\%$ steady-state CUDA Graph capture and completion of all required architectural comparisons. The worker's own completion labels do not count as evidence; any unmet check blocks completion and returns feedback that names the missing evidence. A repeated exit attempt is judged on the same evidence as the first, so the worker cannot get through by asking again. Table~\ref{tab:rules} lists the main checks.

\begin{table}[htbp]
\centering\small
\begin{tabularx}{\linewidth}{@{}P{2.5cm} Y Y@{}}
\toprule
Check & Requirement & If it fails \\
\midrule
Task contract & The contract matches the hash taken at the start of the run & Restore the contract, or start a new run \\
Objective & Metric, quality threshold and timing scope equal the frozen objective & Restore the original objective \\
Profile version & The profile was taken on the delivered commit & Profile the delivered commit again \\
Operator source & The profile shows where each operator comes from, with no PyTorch or Triton model math & Attach the profile, or replace the operators and re-profile \\
Graph coverage & The complete steady-state pipeline is captured, with no model math outside the graph & Capture the full loop and repeat the coverage test \\
Workload state & Measurements reach cache saturation on matched baseline and candidate states & Measure through saturation \\
Quantization & Calibration and precision decisions use real data & Repeat the decision on real data \\
Candidate closure & A losing candidate was completed, tested for correctness and timed end to end & Run the missing full-model comparison \\
Reference route & Each applicable FlashRT implementation is reproduced, and a winner is integrated & Reproduce or integrate it, then re-profile \\
\bottomrule
\end{tabularx}
\caption{Main exit checks. A failed check blocks completion and returns the action needed.}
\label{tab:rules}
\end{table}

\FloatBarrier
\section{Recursive Self-Improvement (RSI): Improve and Reuse}
\label{sec:evolution-design}
\subsection{What improves, and why the loop is recursive}
\label{sec:rhi-def}
Deployment experience compounds across runs only when it improves the system that guides future experiments. In Anydev-Auto, the worker model's weights stay fixed, and recursive self-improvement (RSI) evolves the Verified Harness around the worker: the Verifier's record definitions, evidence retrieval, diagnostic feedback and exit verification rules, as well as the worker's optimization tools, skills and search strategy.

Targeting the Verified Harness has a practical advantage: Verifier decisions can be unit-tested offline in seconds. Given a saved run state, a Verifier deterministically either flags a missing comparison or permits exit, so an earlier and a revised Verifier can be compared directly on historical inputs without rerunning expensive GPU sessions (Section~\ref{sec:paired-replay}). Updated worker tools, skills and search heuristics are validated by regression benchmarks, and their efficiency gains show up in later runs (Section~\ref{sec:reuse}).

\paragraph{How the RSI loop compounds.}
The self-improvement loop compounds across runs in three ways (Figure~\ref{fig:overview}, bottom). First, better records give sharper diagnosis. The cognitive RSI agent diagnoses guidance failures from the Verifier's structured experimental state (tested variants, conditions, rejections and open checks), so a Verifier that records more precisely gives the next RSI cycle better input. Second, the guidance itself is tested. The Verifier asks the worker for empirical evidence, and paired replay asks the same of the cognitive RSI agent: every revision must catch a previously missed check (\emph{Reopen}) and keep earlier correct decisions (\emph{Protect}). Third, improvements carry over to later deployments. Each adopted revision updates the Verified Harness for all subsequent runs, so a failure mode seen once becomes a standing rule.

\paragraph{Bounded recursion and protected acceptance gates.}
To keep the loop safe and prevent reward hacking, some parts sit permanently outside it. The task delivery requirements, the independent acceptance checker and the cognitive RSI agent's own implementation are outside the editable manifest, and structural checks reject a revision that touches them. An RSI revision can change how the Verifier records, retrieves, explains and checks evidence; quality thresholds and acceptance criteria are not among the parts it may edit.

\subsection{The cognitive RSI agent (steps 1--3)}
As the bottom panel of Figure~\ref{fig:overview} shows, the cognitive RSI agent handles the three automated steps that turn completed run records into a tested harness revision. In Stage~1, engineers did the diagnosis and revision.
\begin{enumerate}
\item \textbf{Diagnose: reconstruct the run and find missed checks.} Deterministic scripts first reconstruct the run's factual record, including tested code versions, profiler measurements, Verifier feedback and exit decisions, and keep recorded facts separate from the worker's commentary. The cognitive RSI agent then audits the trajectory with 17 programmatic checks (for example, implementation setup failure, misleading micro-benchmark scope, lost test conditions or an inadequate exit rule) to find where guidance missed a required check.
\item \textbf{Revise: write a Verifier rule and update search tools.} The agent turns the diagnosis into a targeted revision to permitted Verifier instructions, state fields, checking functions or worker search tools. For instance, a revision can ensure that a successful optimization on one attention path does not mark the remaining KV-cache or FFN comparisons as complete.
\item \textbf{Replay test: confirm the correction and keep valid decisions.} Before proposing adoption, the agent runs offline paired replay on saved run snapshots to confirm that the revision fixes the missed check without breaking earlier valid decisions (Section~\ref{sec:paired-replay}).
\end{enumerate}

\subsection{Zero-GPU-cost validation by paired replay}
\label{sec:paired-replay}
To show that a proposed revision works before it is used on hardware, the cognitive RSI agent's replay test (step 3 in Figure~\ref{fig:overview}) runs the earlier and the revised Verifier in isolated processes on the same reconstructed run states. Each revision must pass both a \emph{Reopen} case, in which the revised Verifier catches a missed comparison that the earlier Verifier overlooked, and a \emph{Protect} case, in which earlier valid decisions (such as accepting a verified full-model comparison or keeping a measured slowdown) stay unchanged. Table~\ref{tab:rsi-audit} reports the result for the adopted revision.

\subsection{Human approval and adoption for the next run (step 4)}
Before a replay-tested revision is adopted (step 4 in Figure~\ref{fig:overview}), automated structural checks confirm that the edits stay within the permitted manifest, that the protected acceptance checker, requirements and cognitive RSI agent code are untouched, and that no existing regression tests or replay cases have been removed (Appendix~\ref{app:agent-implementation}). In the current Stage 2 (cognitive RSI agent with human approval) workflow, the cognitive RSI agent packages the run evidence, diagnosis, exact code diff and paired replay results for human approval; once approved, the updated Verifier is adopted for the next optimization run. Post-adoption checks keep monitoring later runs and can roll a revision back immediately, which prepares the ground for fully automatic adoption in Stage 3 (Section~\ref{sec:outlook}).

\FloatBarrier
\section{Results}
\label{sec:results}
We evaluate Anydev-Auto in six parts: a full-stack ablation of the worker agent, Verified Harness and RSI on top of FlashRT (Section~\ref{sec:later-worker}); controlled harness evolution from a matched initial snapshot (Section~\ref{sec:run-setup}); case studies of learned verification rules (Section~\ref{sec:cases}); testing of a cognitive RSI agent revision by offline paired replay (Section~\ref{sec:rsi-results}); experience reuse across runs and its token and cost efficiency (Section~\ref{sec:reuse}); and production deployments across VLA, vision-action, diffusion-action and LLM workloads on NVIDIA and AMD GPUs (Section~\ref{sec:deployments}). The LingBot-VA gains in Sections~\ref{sec:later-worker} and~\ref{sec:run-setup} use Verifier versions from Stage 1 of the RSI loop; Section~\ref{sec:rsi-results} tests the first adopted revision from Stage 2.

\paragraph{Experimental setup.}
Across our evaluations, the worker agent runs in Claude Code powered by Claude Opus 5.5 (with the Verified Harness also supporting Codex and OpenCode) on top of the open-source FlashRT codebase. Before each run, target model checkpoints, input shapes, numerical quality thresholds, and steady-state CUDA Graph profiling procedures are locked in the independent acceptance checker. Latency is measured end to end on the declared model cycle once the cache has reached its steady operating size, and speedups are computed against a reference with the same scope. Appendix~\ref{app:protocol} gives the timing and quality protocol.

\subsection{Full-stack ablation: Agent + Verified Harness + RSI}
\label{sec:later-worker}
Table~\ref{tab:later-worker} shows what each part of Anydev-Auto adds on top of FlashRT~\cite{flashrt}. On LingBot-VA~\cite{lingbot} and NVIDIA Jetson AGX Thor, given the open-source FlashRT engine as context, the worker agent alone reaches $2762.70\text{ ms}$ ($3.37\times$ over the $9309.5\text{ ms}$ BF16 reference). Adding the Verified Harness raises the speedup to $4.86\times$, and adding RSI-evolved verification guidance reaches $920.9\text{ ms}$, $10.1\times$ faster than BF16. The full system is therefore $3.00\times$ faster than the same worker agent running unguided on FlashRT ($2762.70\text{ ms} \to 920.9\text{ ms}$); the $10.1\times$ and $3.37\times$ figures are both measured against BF16. On FLUX 3 Action and NVIDIA RTX 5090, the worker agent alone reaches $771.43\text{ ms}$ ($1.89\times$ over BF16, slightly slower than the official $697\text{ ms}$ FP8 baseline), while the full Anydev-Auto system reaches $275.51\text{ ms}$: $5.29\times$ faster than BF16, $2.53\times$ faster than official FP8 and $2.80\times$ faster than the worker agent alone.

\begin{table}[htbp]
\centering\small
\setlength{\tabcolsep}{5pt}
\begin{tabularx}{\linewidth}{@{}Y r r r r@{}}
\toprule
Model and hardware & BF16 ref. & Agent alone & + Verified Harness & \textbf{+ Verified Harness + RSI} \\
\midrule
\textbf{LingBot-VA} (Jetson AGX Thor) & $9309.5\text{ ms}$ & $2762.70\text{ ms}$ ($3.37\times$) & $4.86\times$ & \textbf{920.9 ms (10.1$\times$)} \\
\textbf{FLUX 3 Action} (RTX 5090) & $1458.62\text{ ms}$ & $771.43\text{ ms}$ ($1.89\times$) & --- & \textbf{275.51 ms (5.29$\times$)} \\
\bottomrule
\end{tabularx}
\caption{What the worker agent, Verified Harness and RSI each add on top of FlashRT. Speedups in parentheses are relative to each model's BF16 reference.}
\label{tab:later-worker}
\end{table}

\subsection{Controlled comparison of harness evolution}
\label{sec:run-setup}
This comparison measures how much RSI improves the Verified Harness itself. We run the same worker agent on LingBot-VA (Jetson AGX Thor, LIBERO benchmark) under three guidance conditions. All runs start from the same initial runtime snapshot; the conditions differ in the guidance given to the worker. Condition A (unguided) is the worker agent on its own: Claude Code with Claude Opus 5.5 optimizes the pipeline without any guidance from the Verified Harness, which only records telemetry, with Verifier feedback and exit enforcement disabled. In Condition B (early Verifier), the worker is guided by the initial Verified Harness procedure. In Condition C (RSI-evolved Verifier), it is guided by the Verified Harness after iterative RSI revisions.

\begin{figure}[htbp]
\centering
\begin{tikzpicture}[x=0.0028cm,y=0.68cm,font=\sffamily]
\foreach \y/\lab/\val/\col/\border/\note in {
  2/{A: Unguided (Passive)}/2976.67/RoadBlue!8/RoadBlue!55/{},
  1/{B: Early Verifier}/2588.36/RoadBlue!16/RoadBlue!70/{\quad\textcolor{RoadBlue!85!black}{\fontsize{8.2}{10}\selectfont$-13.0\%$ vs.\ A}},
  0/{C: RSI-Evolved Verifier}/1313.80/RoadTeal!75/RoadTeal!95!black/{\quad\textcolor{RoadTeal!90!black}{\textbf{$1.97\times$ vs.\ B, $2.27\times$ vs.\ A}}}
} {
  \filldraw[fill=\col,draw=\border,rounded corners=2pt,line width=0.7pt] (0,\y-0.33) rectangle (\val,\y+0.33);
  \node[anchor=east,font=\sffamily\fontsize{8.8}{10.5}\selectfont,text=RoadBlue!95!black] at (-55,\y) {\lab};
  \node[anchor=west,font=\sffamily\fontsize{8.8}{10.5}\selectfont,text=RoadBlue!95!black] at (\val+45,\y) {\textbf{\val\ ms}\note};
}
\draw[RoadBlue!75,line width=0.8pt] (0,-0.55) -- (0,2.55);
\end{tikzpicture}
\caption{Controlled comparison on LingBot-VA (Jetson AGX Thor, LIBERO) from an identical initial snapshot: unguided agent (passive recording) vs.\ early Verifier vs.\ RSI-evolved Verifier. A stops at the default FP8 delivery; B delivers validated FP8 and blocks a $2111.90\text{ ms}$ NVFP4 candidate that fails the quality gate; C cuts latency by $55.9\%$ relative to A and keeps the full schedule (minimum action cosine $0.999323$). Lower is better.}
\label{fig:arms}
\end{figure}
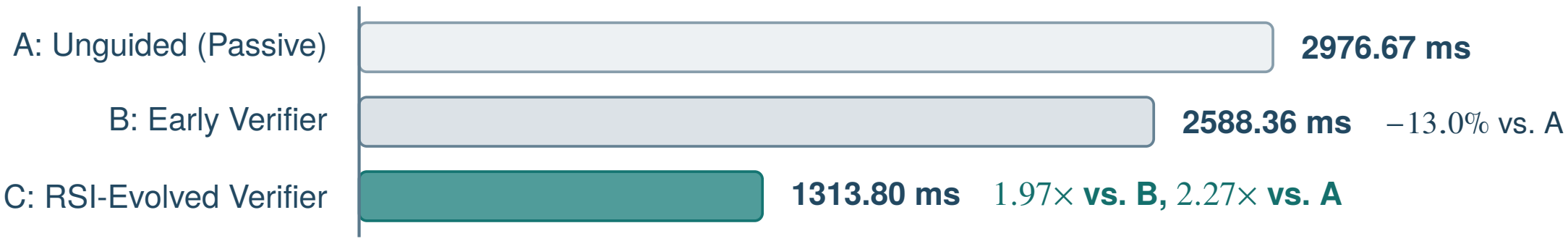

Latency falls from A to C (Figure~\ref{fig:arms}). Condition A stops at $2976.67\text{ ms}$. Condition B reaches $2588.36\text{ ms}$ and correctly blocks a faster $2111.90\text{ ms}$ NVFP4 candidate that failed the LIBERO quality threshold. Condition C reaches $1313.80\text{ ms}$ ($2370.1\text{ ms}$ on RoboTwin, $10.2\times$ over BF16), $1.97\times$ faster than the early Verifier and $2.27\times$ faster than the unguided agent, while keeping the full denoising schedule ($21/26$ video and $51$ action steps) with a minimum action cosine of $0.999323$. This comparison and the ablation in Section~\ref{sec:later-worker} are separate experiments, so their unguided and guided latencies should not be compared with each other. The $920.9\text{ ms}$ result there uses a later Verifier version; Appendix~\ref{app:protocol} explains how the two sections count denoising steps.

\FloatBarrier
\subsection{How RSI turns run lessons into persistent verification rules}
\label{sec:expert-corrections}
\label{sec:evolution-results}
\label{sec:cases}
\begin{figure}[htbp]
\centering
\resizebox{\linewidth}{!}{%
\begin{tikzpicture}[
 font=\sffamily,
 colhdr/.style={font=\sffamily\bfseries\fontsize{8.5}{10}\selectfont,text=RoadBlue!85!black,align=center},
 c1/.style={draw=RoadBlue!50,rounded corners=3.5pt,fill=white,line width=0.7pt,text width=4.35cm,minimum height=1.22cm,align=left,font=\sffamily\fontsize{8.5}{10.5}\selectfont,inner sep=7pt},
 c2/.style={draw=RoadBlue!65,rounded corners=3.5pt,fill=RoadBlue!4,line width=0.7pt,text width=4.55cm,minimum height=1.22cm,align=left,font=\sffamily\fontsize{8.5}{10.5}\selectfont,inner sep=7pt},
 c3/.style={draw=RoadTeal!75,rounded corners=3.5pt,fill=RoadTeal!6,line width=0.8pt,text width=4.45cm,minimum height=1.22cm,align=left,font=\sffamily\fontsize{8.5}{10.5}\selectfont,inner sep=7pt},
 arr/.style={-{Latex[length=2mm,width=1.5mm]},draw=RoadBlue!80,line width=0.85pt},
 tarr/.style={-{Latex[length=2mm,width=1.5mm]},draw=RoadTeal!85!black,line width=0.85pt}]

\filldraw[fill=RoadLight!55,draw=RoadBlue!20,rounded corners=5pt] (-2.60, -4.10) rectangle (13.95, 1.20);

\node[colhdr] at (0, 0.88) {1. Observed failure mode};
\node[colhdr] at (5.65, 0.88) {2. Verified Harness / RSI rule};
\node[colhdr,text=RoadTeal!90!black] at (11.3, 0.88) {3. Outcome};
\draw[RoadBlue!25,line width=0.5pt] (-2.35, 0.58) -- (13.65, 0.58);

\node[c1] (a) at (0, -0.15) {{\bfseries\color{RoadBlue}Case 1: premature exit}\par\vspace{1.5pt}Four exit attempts blocked after kernel setup friction};
\node[c2] (b) at (5.65, -0.15) {{\bfseries\color{RoadBlue}Separate bugs from slowdowns}\par\vspace{1.5pt}Verify whether candidate kernel actually ran in full model};
\node[c3] (c) at (11.3, -0.15) {{\bfseries\color{RoadTeal!85!black}Faster delivery}\par\vspace{1.5pt}FA4 + NVFP4 integrated (\textbf{1407.7 ms} on LIBERO)};
\draw[arr] (a) -- (b); \draw[tarr] (b) -- (c);

\node[c1] (d) at (0, -1.70) {{\bfseries\color{RoadBlue}Case 2: launch-count trap}\par\vspace{1.5pt}Fusing quantization removes 4,320 launches per cycle};
\node[c2] (e) at (5.65, -1.70) {{\bfseries\color{RoadBlue}Require a full-pipeline test}\par\vspace{1.5pt}End-to-end measurement reveals $+257\text{ ms}$ slowdown};
\node[c3] (f) at (11.3, -1.70) {{\bfseries\color{RoadTeal!85!black}Negative result kept}\par\vspace{1.5pt}Keeps its conditions so the test is not repeated};
\draw[arr] (d) -- (e); \draw[tarr] (e) -- (f);

\node[c1] (g) at (0, -3.25) {{\bfseries\color{RoadBlue}Case 3: partial closure}\par\vspace{1.5pt}One attention win used to close residual KV-cache work};
\node[c2] (h) at (5.65, -3.25) {{\bfseries\color{RoadBlue}Track candidates separately}\par\vspace{1.5pt}Require evidence for each candidate per operator};
\node[c3] (i) at (11.3, -3.25) {{\bfseries\color{RoadTeal!85!black}Automated RSI exit rule}\par\vspace{1.5pt}Keeps unfinished attention and FFN checks open};
\draw[arr] (g) -- (h); \draw[tarr] (h) -- (i);

\end{tikzpicture}}
\caption{Three RSI episodes, from run observation to a standing Verified Harness rule.}
\label{fig:corrections}
\end{figure}
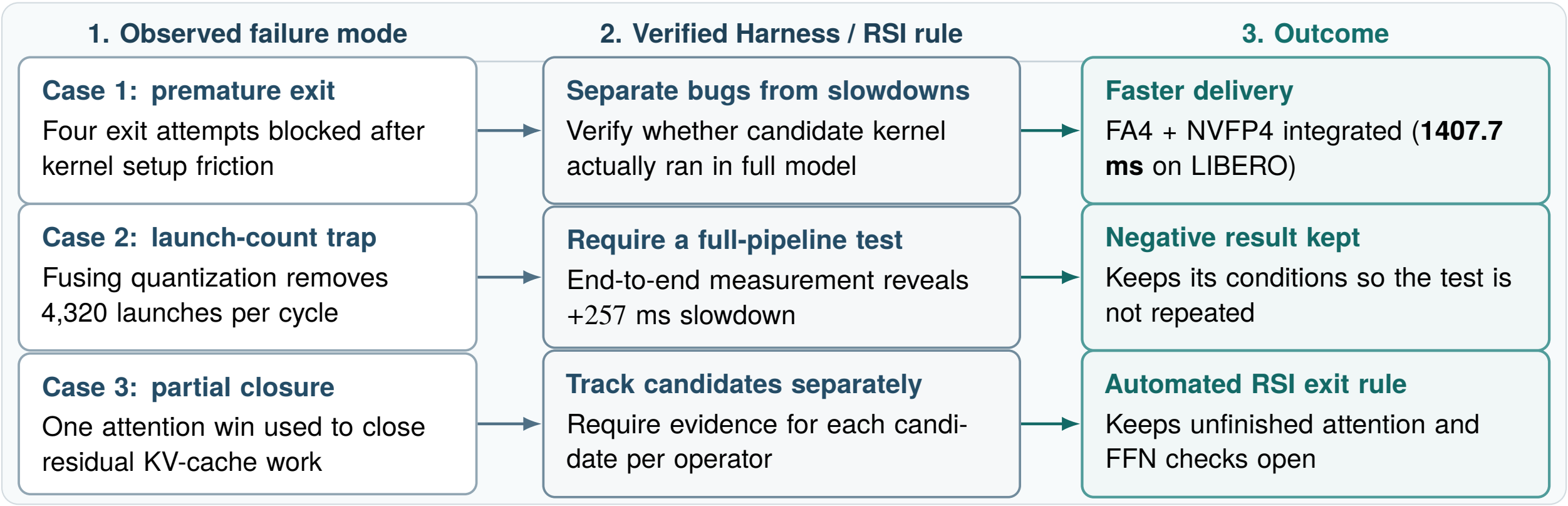

Figure~\ref{fig:corrections} traces three episodes in which a failure mode led to a Verifier rule. The first two come from runs between Conditions B and C. The third comes from reviewing the Condition C run itself, so its rule applies to later runs.

\paragraph{Case 1: reopening optimizations abandoned too early.}
In an intermediate run, the worker agent tried to exit four times after running into integration problems while testing new attention and low-precision matrix kernels. The Verifier distinguished an \emph{untested setup error} from a \emph{measured slowdown}, blocked all four exit attempts and directed the worker to complete the missing full-model evaluations. The worker fixed the integration issues, deployed FP8 FlashAttention-4 with NVFP4 matrix kernels and delivered $1407.7\text{ ms}$ on LIBERO.

\paragraph{Case 2: keeping a counter-intuitive full-model negative result.}
In a later run, revised exit checks required the worker to test whether removing separate quantization kernels could speed up the full pipeline. Under matched production workloads, fusing those kernels removed $4,320$ kernel launches per cycle but increased end-to-end latency by $257\text{ ms}$. The Verifier recorded the $257\text{ ms}$ slowdown and its workload conditions in experimental state, so the change was rejected ($1405.0\text{ ms}$ delivery) and later guidance has no reason to ask for the same test again.

\paragraph{Case 3: testing every candidate on an operator.}
Analysis of the Condition C run ($1313.80\text{ ms}$ on LIBERO, $2370.1\text{ ms}$ on RoboTwin) showed that the worker had treated one successful attention optimization as enough to close the remaining KV-cache candidates. The resulting rule tracks each candidate implementation on an operator separately, so one optimization win cannot hide remaining speedups on the same operator.

\FloatBarrier

\subsection{A cognitive RSI agent revision tested by paired replay}
\label{sec:rsi-results}
\label{sec:rhi-results}
Case 3 is an example of Stage 2 of our roadmap: after an engineer started the cycle, the cognitive RSI agent diagnosed a guidance gap and wrote a rule revision to close it. From the saved run records, it found that the earlier Verifier accepted the worker's completion claim whenever one optimization on an operator succeeded, even if other required comparisons on that operator were still untested.

The cognitive RSI agent wrote a revised exit-verification rule that requires explicit empirical evidence, or a documented blocker, for each candidate implementation of a model operation, whether or not another optimization on that operation succeeded.

The revision is tested on eight saved inputs reconstructed from run records (Table~\ref{tab:rsi-audit}). It corrects both missed checks, one on attention and one on a feed-forward network (FFN) block, so the rule is not tied to one operation. It keeps all six earlier decisions, which include a measured slowdown and a completed comparison of alternative implementations.

The revision that was adopted is the agent's third attempt. Two earlier attempts were rolled back before the third passed every adoption check and was approved. The audit in Table~\ref{tab:rsi-audit} was recorded after adoption and compares the adopted Verifier with the one the agent started from.

\begin{table}[htbp]
\centering\small
\begin{tabularx}{\linewidth}{@{}P{3.5cm} r P{2.7cm} P{2.9cm} Y@{}}
\toprule
Case type & Cases & Earlier Verifier & RSI-revised Verifier & Result \\
\midrule
\textbf{Reopen} (attention, FFN) & 2 & Permits completion & Blocks exit and names the missing check & 2 of 2 corrected \\
\textbf{Protect} (measured slowdowns, completed comparisons) & 6 & Correct decision & Same decision & 6 of 6 unchanged \\
\bottomrule
\end{tabularx}
\caption{Paired replay audit of the cognitive RSI agent's adopted revision. Inputs are reconstructed from run records, and replay needs no new optimization run.}
\label{tab:rsi-audit}
\end{table}

\subsection{Experience reuse and cost reduction}
\label{sec:reuse}
\label{sec:search-effort}
Besides producing faster engines, RSI lowers the cost and search effort of later deployments by reusing evolved harness rules, profiling tools and search strategies.

In an optimization study on Deformable DETR (Table~\ref{tab:reuse}), the first optimization run, without RSI experience, reduced latency from $10.87\text{ ms}$ to $5.47\text{ ms}$ ($1.99\times$). A second run on the same model that reused the RSI-improved harness, tools and search strategy reached $5.34\text{ ms}$ ($2.04\times$) with $94.5\%$ fewer input tokens ($226\text{K}$ vs.\ $4,125\text{K}$), $59.3\%$ fewer output tokens ($35\text{K}$ vs.\ $86\text{K}$) and $60.2\%$ less context ($125\text{K}$ vs.\ $314\text{K}$).

\begin{table}[htbp]
\centering\small
\begin{tabularx}{\linewidth}{@{}Y r r r r@{}}
\toprule
Deformable DETR run & Latency (ms) & Input tokens & Output tokens & Peak context \\
\midrule
Baseline reference & 10.87 & --- & --- & --- \\
Ours w/o RSI & 5.47 & 4,125K & 86K & 314K \\
\textbf{Ours with RSI} & \textbf{5.34} & \textbf{226K ($-94.5\%$)} & \textbf{35K ($-59.3\%$)} & \textbf{125K ($-60.2\%$)} \\
\bottomrule
\end{tabularx}
\caption{Reusing RSI experience on Deformable DETR achieves slightly lower latency while reducing agent input tokens by $94.5\%$.}
\label{tab:reuse}
\end{table}

\paragraph{API cost per run (\$110--\$125).}
Even on a large multi-stage pipeline such as LingBot-VA on Jetson AGX Thor, a complete optimization run costs \$111.07 to \$124.02 in Claude Opus 5.5 API fees at standard commercial token rates. Work that previously took three to six months of specialized systems engineering becomes an automated workflow costing roughly \$120 per run, and RSI reuse lowers the cost of later runs further.

\FloatBarrier

\subsection{Deployment results across models and hardware}
\label{sec:deployments}
With the worker agent, Verified Harness and RSI on top of FlashRT, Anydev-Auto produces state-of-the-art deployment engines for Physical AI
(VLA, vision-action and diffusion-action) and LLM architectures on NVIDIA and AMD accelerators (Table~\ref{tab:more-deployments}):
\begin{itemize}
\item \textbf{LingBot-VA on Jetson AGX Thor ($10.1\times$ over BF16).} Reaches $920.9\text{ ms}$ (minimum action cosine $0.99787$ over $48$ real evaluation chunks) in a single optimization run with the evolved harness. Table~\ref{tab:ladder} lists the nine cumulative implementation stages in that run ($1374.3\text{ ms} \to 920.9\text{ ms}$). The final pipeline runs $53,228$ native kernel launches inside CUDA Graphs, with no PyTorch ATen or Triton calls (profiler breakdown in Appendix~\ref{app:artifact}).
\item \textbf{FLUX 3 Action on RTX 5090 ($5.29\times$ over BF16, $2.53\times$ over official FP8).} Reaches $275.51\text{ ms}$ per 32-action chunk while keeping all four sampling steps and classifier-free guidance, with $42.08\%$ closed-loop task success on RoboLab-120, above the $41.60\pm0.46\%$ BF16 reference~\cite{fluxrepo,anydevblog}.
\item \textbf{$\pi_{0.5}$ on edge, workstation and datacenter GPUs.} $20.33\text{ ms}$ on Jetson AGX Thor ($6.49\times$ faster than PyTorch, $2.45\times$ faster than TensorRT), $9.36\text{ ms}$ on RTX 5090 ($26.07\times$ faster than OpenPI, $3.38\times$ faster than FluxVLA) and $16.4\text{ ms}$ on AMD MI350X ($2.47\times$ faster than compiled FP8).
\item \textbf{GR00T N1.7 on Jetson AGX Thor.} $23.7\text{ ms}$, $5.32\times$ faster than PyTorch and $1.69\times$ faster than NVIDIA TensorRT NVFP4 ($40\text{ ms}$).
\item \textbf{Flint LLM on RTX 5090.} $680\text{ tokens/s}$ (NVFP4, batch 1, 1K context), $3.08\times$ faster than \texttt{llama.cpp} ($221\text{ tokens/s}$) and $2.55\times$ faster than \texttt{vLLM} ($267\text{ tokens/s}$).
\end{itemize}

\begin{table}[!htbp]
\centering\small
\setlength{\tabcolsep}{4pt}
\begin{tabularx}{\linewidth}{@{}l Y r Y@{}}
\toprule
Model & Hardware and execution mode & Anydev-Auto & Production baselines (Anydev-Auto speedup) \\
\midrule
\textbf{LingBot-VA} & Jetson AGX Thor, MXFP4 + FA4, Full Schedule (LIBERO) & \textbf{920.9 ms} & BF16 9309.5 ms (\textbf{10.1$\times$}); Agent alone 2762.70 ms (\textbf{3.00$\times$}) \\
\textbf{LingBot-VA} & Jetson AGX Thor, Full Schedule (RoboTwin) & \textbf{2370.1 ms} & BF16 24187.4 ms (\textbf{10.2$\times$}) \\
\textbf{FLUX 3 Action} & RTX 5090, 4-step CFG (RoboLab-120) & \textbf{275.51 ms} & BF16 1458.62 ms (\textbf{5.29$\times$}); Official FP8 697 ms (\textbf{2.53$\times$}) \\
\textbf{$\pi_{0.5}$} & Jetson AGX Thor, NVFP4 + FA4, 2-view & \textbf{20.33 ms} & PyTorch 132 ms (\textbf{6.49$\times$}); TensorRT 49.9 ms (\textbf{2.45$\times$}) \\
\textbf{$\pi_{0.5}$} & RTX 5090, FP8, 2-view & \textbf{9.36 ms} & OpenPI 244 ms (\textbf{26.07$\times$}); FluxVLA 31.65 ms (\textbf{3.38$\times$}) \\
\textbf{$\pi_{0.5}$} & AMD MI350X, FP8 & \textbf{16.4 ms} & Compiled FP8 40.5 ms (\textbf{2.47$\times$}) \\
\textbf{GR00T N1.7} & Jetson AGX Thor & \textbf{23.7 ms} & PyTorch 126 ms (\textbf{5.32$\times$}); TensorRT NVFP4 40 ms (\textbf{1.69$\times$}) \\
\textbf{Flint (LLM)} & RTX 5090, NVFP4, batch 1, 1K context & \textbf{680 tok/s} & llama.cpp 221 tok/s (\textbf{3.08$\times$}); vLLM 267 tok/s (\textbf{2.55$\times$}) \\
\bottomrule
\end{tabularx}
\caption{End-to-end Anydev-Auto deployments on top of FlashRT across models and hardware platforms. Latency is lower-is-better; Flint LLM throughput is higher-is-better.}
\label{tab:more-deployments}
\end{table}

\begin{table}[!htbp]
\centering\small
\setlength{\tabcolsep}{5pt}
\begin{tabularx}{\linewidth}{@{}P{1.4cm} Y r r@{}}
\toprule
Stage & Cumulative runtime optimization on FlashRT (LingBot-VA / Thor) & Latency (ms) & Speedup vs.\ BF16 \\
\midrule
Ref. & Baseline BF16 reference pipeline & 9309.5 & $1.00\times$ \\
1 & Initial native CUDA Graph pipeline integration & 1374.3 & $6.77\times$ \\
2 & FP8 FlashAttention-4 (FA4) across all self-attention layers & 1096.0 & $8.49\times$ \\
3 & Custom fused cross-attention kernels & 1058.7 & $8.79\times$ \\
4 & Programmatic Dependent Launch (PDL) hardware scheduling & 1037.1 & $8.98\times$ \\
5 & Fused FA4 output quantization directly into next GEMM input & 1021.3 & $9.12\times$ \\
6 & Prompt-conditioned cross-attention projection folding & 993.4 & $9.37\times$ \\
7 & Merged KV-cache commit and video-token compute kernels & 981.5 & $9.48\times$ \\
8 & Sub-byte MXFP4 matrix multiplication execution tier & 941.1 & $9.89\times$ \\
9 & \textbf{Final residual, normalization and GEMM-epilogue fusion} & \textbf{920.9} & \textbf{10.1$\times$} \\
\bottomrule
\end{tabularx}
\caption{Nine cumulative optimization stages within a single Anydev-Auto run taking LingBot-VA on Jetson AGX Thor from initial CUDA Graph capture ($1374.3\text{ ms}$) to the final $920.9\text{ ms}$ native engine ($10.1\times$ over BF16).}
\label{tab:ladder}
\end{table}

\paragraph{What the agent found.}
Table~\ref{tab:found} groups the measured steps after the initial graph pipeline by type. The initial pipeline itself accounts for the step from the $9309.5\text{ ms}$ reference to $1374.3\text{ ms}$; the table covers the remaining $453.4\text{ ms}$. Precision and attention changes give most of this reduction, and four fusion steps of $11.9$ to $37.3\text{ ms}$ each add up to $85.2\text{ ms}$. Each stage is measured on top of the one before it, so every verified gain becomes the starting point for the next: this is the inner level of recursion described in Section~\ref{sec:intro}. Reductions are measured in this order, so a step's share would differ in another order.

\begin{table}[!htbp]
\centering\small
\begin{tabularx}{\linewidth}{@{}P{4.2cm} Y r r@{}}
\toprule
Type of change & Stages in Table~\ref{tab:ladder} & Reduction (ms) & Share \\
\midrule
Attention kernel and precision & 2 (FP8 FA4), 8 (MXFP4) & 318.7 & $70.3\%$ \\
Operator fusion & 3 (cross-attention), 5 (output quantization), 7 (KV commit), 9 (residual, norm, epilogue) & 85.2 & $18.8\%$ \\
Reuse of fixed computation & 6 (prompt-conditioned projection folding) & 27.9 & $6.2\%$ \\
Launch scheduling & 4 (PDL) & 21.6 & $4.8\%$ \\
\midrule
\textbf{Total} & $1374.3 \to 920.9\text{ ms}$ & \textbf{453.4} & \\
\bottomrule
\end{tabularx}
\caption{Optimizations found after the initial CUDA Graph pipeline on LingBot-VA, grouped by type.}
\label{tab:found}
\end{table}

\FloatBarrier
\section{Related Work}
\paragraph{Recursive self-improvement for AI infrastructure.}
Anydev-Auto belongs to a line of concurrent work that applies RSI to the software that runs AI models. InfraRSI optimizes distributed training through a fixed task contract, a 16-item verifier and an experience bank that carries measured results across GPU types~\cite{infrarsi}. OpenRSI runs agents on SGLang-Omni serving tasks against an independent verifier and has merged fourteen pull requests upstream~\cite{openrsi}; its Index packages open projects as tasks with a verifier that the agent cannot alter~\cite{openrsiindex}. RSIBench-Infra measures how well agents optimize training and inference on twenty tasks, with evaluation isolated from the agent~\cite{rsibench}. QDA uses an agent to design quantization recipes, scored by an evaluator whose reference traces are hidden from the agent~\cite{qda}. Like these systems, Anydev-Auto separates acceptance from the agent that is being evaluated. It differs in what carries over between runs (Table~\ref{tab:positioning}): RSI in Anydev-Auto edits the rules by which the Verifier records, reopens and closes experiments, and tests each edit in paired replay before adoption.

\begin{table}[!htbp]
\centering\small
\setlength{\tabcolsep}{4pt}
\begin{tabularx}{\linewidth}{@{}P{2.6cm} P{2.9cm} Y Y@{}}
\toprule
System & Target & How a result is accepted & What is carried forward \\
\midrule
STOP, DGM~\cite{stop,dgm} & Agent code & Task or benchmark score & Edited agent code \\
InfraRSI~\cite{infrarsi} & Training configuration and code & Task contract, 16-item verifier and fresh re-run & Experience bank of measured results \\
OpenRSI~\cite{openrsi} & Serving runtime & Independent verifier, then maintainer review & Lessons from each round; merged code as new baseline \\
QDA~\cite{qda} & Quantization recipe & Hidden-trace KL score; final test benchmarks & Scores and notes within a search \\
\textbf{Anydev-Auto} & Complete Physical AI pipeline & Exit checks and independent acceptance checker & \textbf{Revised Verifier rules, tested by paired replay} \\
\bottomrule
\end{tabularx}
\caption{Anydev-Auto and related self-improving systems, compared by mechanism.}
\label{tab:positioning}
\end{table}

\paragraph{Execution engines and full-pipeline optimization.}
FlashRT shows that isolated fast kernels do not by themselves make fast end-to-end Physical AI pipelines, and introduces deep operator fusion, launch overlap and persistent state reuse~\cite{flashrt}. Anydev-Auto runs on top of FlashRT: the worker agent uses and extends FlashRT to build custom runtime pipelines, while the Verified Harness and RSI loop govern experimental validation and accumulate deployment knowledge across runs.

\paragraph{Agentic kernel and deployment optimization.}
AutoTVM and Ansor pioneered hardware-guided search over tensor programs~\cite{autotvm,ansor}. More recently, KernelBench evaluates LLM-generated kernels, KernelEvolve scales agentic kernel coding across accelerators~\cite{kernelbench,kernelevolve,metablog}, and Houmao shows how local plateaus and misattributed failures stall unguided search~\cite{houmao}. LLM4LLM and KernelOPT add workload-aware validation and layered verification~\cite{llm4llm,kernelopt}. Anydev-Auto moves from isolated kernel synthesis to the deployment of complete Physical AI models. Its stateful Verified Harness links every measurement to its code and workload conditions, recovers experimental state after context compaction and enforces end-to-end exit verification.

\paragraph{Self-improving agents and harnesses.}
Classical recursive self-improvement systems, such as STOP~\cite{stop}, the Darwin G\"odel Machine~\cite{dgm} and reflective prompt evolution in GEPA~\cite{gepa}, usually modify the generator agent or its prompt directly. In hardware deployment optimization, each evaluation takes hours of GPU execution. Anydev-Auto applies RSI to the Verified Harness instead: the worker's weights stay fixed, and the Verifier and search tools around it evolve. Candidate Verifier revisions can then be validated deterministically in seconds by offline paired replay (\emph{Reopen} + \emph{Protect}), while the delivery acceptance gates stay locked.

\FloatBarrier
\section{Outlook: Toward Fully Automatic Deployment}
\label{sec:outlook}
Each optimization run adds to what Anydev-Auto can reuse: hardware bottlenecks met today become automated verification rules and reusable search templates for later runs. Our next milestones complete the move from Stage 2 (cognitive RSI agent with human approval) to Stage 3 (fully automatic RSI):

\paragraph{1. Scaling multi-generation RSI across models, hardware and closed-loop control benchmarks.}
Building on the controlled harness-evolution result ($2.27\times$ speedup), the Deformable DETR reuse result ($94.5\%$ token reduction), and deployments across NVIDIA Jetson AGX Thor, RTX 5090 and AMD MI350X, we are extending multi-generation RSI benchmarks to additional model families and edge robotics SoCs under matched compute budgets, pairing numerical fidelity gates with automated closed-loop control benchmark evaluations (such as LIBERO, RoboTwin and RoboLab-120).

\paragraph{2. Completing the move to Stage 3 (fully automatic RSI).}
Today, human reviewers approve the cognitive RSI agent's revisions after inspecting the paired replay audit. We are tracking reviewer acceptance rates and how well revisions generalize to later runs. Revisions that pass paired replay (\emph{Reopen} + \emph{Protect}) and structural manifest checks will then be promoted automatically, and revision cycles will start without a request from an engineer, with continuous post-adoption monitoring and immediate rollback, while delivery requirements and the independent acceptance checker stay protected outside the loop.

\paragraph{Scope of the reported results.}
Each reported endpoint comes from one optimization run and is measured under the protocol of its own task, so latencies from different tables are not pooled. Action cosine measures numerical fidelity on recorded inputs; task success is a separate measure, reported here for FLUX 3 Action. Paired replay shows that a revision changes Verifier decisions as intended, and later optimization runs measure its effect on delivered speed.

\section{Conclusion}
Anydev-Auto applies recursive self-improvement to AI inference infrastructure. It turns Physical AI deployment from three to six months of manual engineering into an automated, self-improving workflow that costs roughly \$110--\$125 per run. It combines a worker agent, a Verified Harness and recursive self-improvement (RSI) to search for, validate, improve and reuse optimization knowledge, and produces the fastest engine for Physical AI on top of FlashRT.

On LingBot-VA and Jetson AGX Thor, the worker agent alone reaches $3.37\times$ over BF16, adding the Verified Harness reaches $4.86\times$, and the full system with RSI reaches $10.1\times$ ($920.9\text{ ms}$) with $100\%$ native CUDA Graph execution. Under controlled conditions, the evolved Verified Harness yields an engine $2.27\times$ faster than unguided search. Reusing RSI experience on Deformable DETR cuts input tokens by $94.5\%$, and the production deployments beat official FP8, TensorRT and vLLM baselines by $1.69\times$ to $2.55\times$ (and standard frameworks by up to $26.07\times$) across FLUX 3 Action, $\pi_{0.5}$, GR00T N1.7 and Flint LLM. The cognitive RSI agent now diagnoses guidance gaps and writes replay-tested harness rules; removing per-revision approval is the main remaining step to fully automatic Physical AI deployment.

\FloatBarrier
\clearpage
\appendix
\section{Steady-State Profiler Verification of the 920.9 ms LingBot-VA Engine}
\label{app:artifact}
The $920.9\text{ ms}$ LingBot-VA deployment on Jetson AGX Thor (Section~\ref{sec:deployments}, Table~\ref{tab:ladder}) integrates sub-byte MXFP4/NVFP4 GEMM quantization, FP8 FlashAttention-4 (FA4), fused residual/normalization/RoPE epilogues, merged KV-cache dataflow, native CUTLASS Conv3D VAE encoding, Programmatic Dependent Launch (PDL) overlap, and cross-stage CUDA Graphs.

Table~\ref{tab:profile} gives the hardware profiler breakdown for chunks 44--45 in steady state. All $53,228$ native kernel launches run inside four captured CUDA Graphs, with no launches outside the graphs and no fallback calls to PyTorch ATen or Triton.

\begin{table}[!htbp]
\centering\small
\setlength{\tabcolsep}{5pt}
\begin{tabularx}{\linewidth}{@{}Y r r@{}}
\toprule
Kernel family (steady-state two-chunk hardware profile) & Launches & Summed kernel time (ms) \\
\midrule
Quantized GEMM (MXFP4 / NVFP4 execution tiers) & 26,636 & 1364.13 \\
FP8 FlashAttention-4 (FA4) attention & 4,376 & 382.76 \\
Model-specific fused epilogue, norm, RoPE and KV kernels & 21,866 & 178.02 \\
CUTLASS native Conv3D (VAE encoding) & 350 & 16.87 \\
\midrule
\textbf{Total inside captured CUDA Graphs (0 outside, 0 ATen/Triton)} & \textbf{53,228} & \textbf{1941.78} \\
\bottomrule
\end{tabularx}
\caption{Two-chunk steady-state hardware profile of the $920.9\text{ ms}$ LingBot-VA engine on Jetson AGX Thor. Summed kernel durations ($1941.78\text{ ms}$) exceed the $1848.5\text{ ms}$ two-chunk wall-clock span ($920.9\text{ ms/chunk}$ median) due to hardware launch overlap via PDL.}
\label{tab:profile}
\end{table}

\section{Timing and Quality Protocol}
\label{app:protocol}
\paragraph{What a comparison fixes.}
A comparison fixes the checkpoint, input shapes, required outputs, sampling work, inputs and noise, cache state, timing boundary and quality threshold. A cache is saturated when it has reached the steady operating size of the task. Samples taken while the cache is still growing are not reported as steady state.

\paragraph{Timing of the $920.9$ ms engine.}
This run keeps all $20$ video and $50$ action denoising steps of the upstream LIBERO configuration. Section~\ref{sec:run-setup} also counts the padded final step at $t=0$, which gives $21$ and $51$ for the same configuration. The timed interval covers server inference and cache computation, including native VAE encoding, in-graph noise and zero-copy input and output. Text reset is outside the steady-state interval.

\paragraph{Quality.}
Matched-input replay compares two implementations on the same recorded inputs, random noise and model state, and action cosine measures how similar their output action vectors are. The $920.9\text{ ms}$ engine is checked on $48$ real chunks with reference state and noise, against a minimum per-chunk threshold of $0.99$; the measured minimum is $0.99787$. FLUX 3 Action keeps all four sampling steps and classifier-free guidance, reports median latency per 32-action chunk and is also evaluated by closed-loop task success on RoboLab-120.

\section{Cognitive RSI Agent Implementation and Formal Objective}
\label{app:agent-implementation}
\label{app:method-objective}
\paragraph{Protected manifest and paired replay isolation.}
An explicit manifest lists the editable Verifier instructions, state record definitions and verification functions. The independent acceptance checker, task delivery requirements and cognitive RSI agent implementation stay outside the manifest. Hashes of the task contract and of the agent's files expose any change to them. Structural checks enforce schema compatibility and make sure that existing regression tests and replay cases cannot be deleted. Paired replay runs the earlier Verifier and the revised Verifier in separate OS processes, checks module provenance and confirms that all adoption gates pass without override (\texttt{force\_override: false}).

\paragraph{Formal deployment and RSI objective.}
Let $d$ identify the model checkpoint, target device, workload shapes, and cache saturation conditions, and let $p$ be an executable engine implementation built on FlashRT. An optimization run minimizes latency $L_d(p)$ subject to passing the locked acceptance test $C_d(p)=\mathrm{accept}$ (which fixes required denoising work, timing boundaries, CUDA Graph capture, and numerical quality thresholds):
\begin{equation}
 p_d^\star \in \underset{p:\ C_d(p)=\mathrm{accept}}{\arg\min}\ L_d(p).
\end{equation}

Let $h_k$ identify generation $k$ of the Verified Harness and $B$ a total optimization-run budget (including worker and cognitive RSI agent tokens, compilation, and hardware execution). The expected deployment utility across tasks $d$ is
\begin{equation}
 J_B(h_k)=\mathbb E_d\!\left[U_d\!\left(p_{\mathrm{best}}(d,h_k,B)\right)\right],
\end{equation}
where $p_{\mathrm{best}}(d,h_k,B)$ is the fastest accepted engine found within budget $B$. In RSI terms, a harness revision $h_{k+1}$ improves on $h_k$ when it passes offline paired replay ($\text{Reopen} + \text{Protect}$) and achieves $J_B(h_{k+1}) > J_B(h_k)$ on subsequent deployment runs.

\end{document}